\PassOptionsToPackage{dvipsnames,table}{xcolor}
\documentclass[11pt,letterpaper]{style}

\usepackage[numbers]{natbib}   
\usepackage{graphicx}
\usepackage{booktabs}
\usepackage{amsmath,amssymb}
\usepackage{etoolbox}
\usepackage[capitalize]{cleveref}   

\usepackage{multirow}
\usepackage{colortbl}
\usepackage{makecell}
\newcommand{\ours}{DocTwin\xspace}
\newcommand{\oursdet}{DocTwin-Det\xspace}
\newcommand{\oursbench}{DocTwin-Bench\xspace}  
\newcommand{\ourstrain}{DocTwin-Train\xspace}  
\newcommand{\oursvl}{Qwen3-VL-8B\,+\,\ours}  
\definecolor{pendcolor}{HTML}{ED8D5A}

\usepackage{pifont}
\newcommand{\cmark}{\ding{51}}
\newcommand{\xmark}{\ding{55}}

\newcommand{\Fone}{F1\xspace}
\newcommand{\Ftwo}{F2\xspace}
\newcommand{\Fthree}{F3\xspace}

\makeatletter
\newcommand{\arxivwidth}[2]{\@namedef{dt@w@#1}{#2}}
\let\dt@includegraphics\includegraphics
\renewcommand{\includegraphics}[2][]{%
  \ifcsname dt@w@#2\endcsname
    \dt@includegraphics[width=\csname dt@w@#2\endcsname\linewidth]{#2}%
  \else
    \dt@includegraphics[#1]{#2}%
  \fi}
\AtBeginDocument{%
  \let\dt@resizebox\resizebox
  \renewcommand{\resizebox}[3]{%
    \begingroup\sbox\z@{#3}%
    \ifdim\wd\z@>#1\relax\dt@resizebox{#1}{#2}{\usebox\z@}\else\usebox\z@\fi
    \endgroup}}
\AtBeginEnvironment{table*}{\let\footnotesize\scriptsize}
\makeatother
\titlespacing*{\paragraph}{0pt}{0.4ex plus 0.2ex minus 0.1ex}{1em}
\arxivwidth{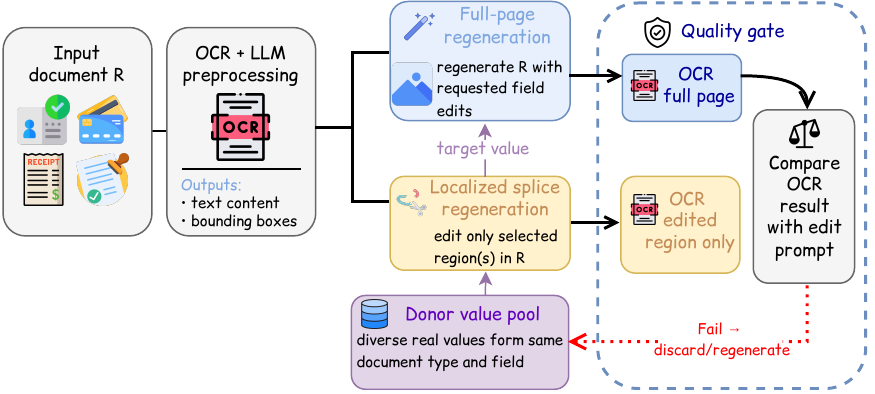}{0.62}
\arxivwidth{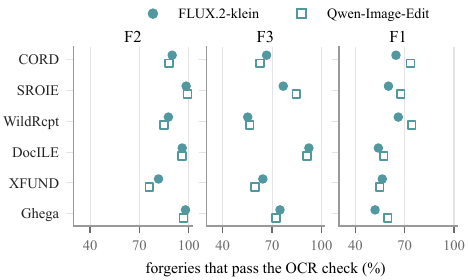}{0.5}
\arxivwidth{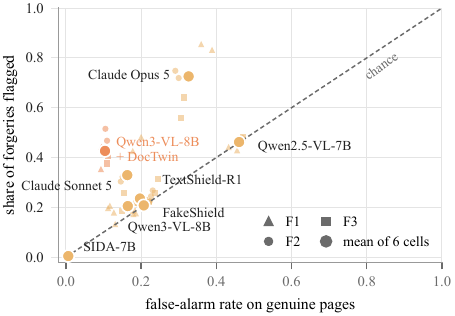}{0.48}
\arxivwidth{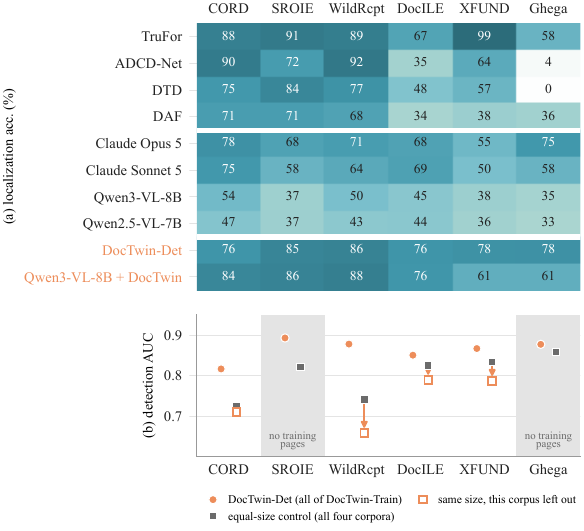}{0.64}
\arxivwidth{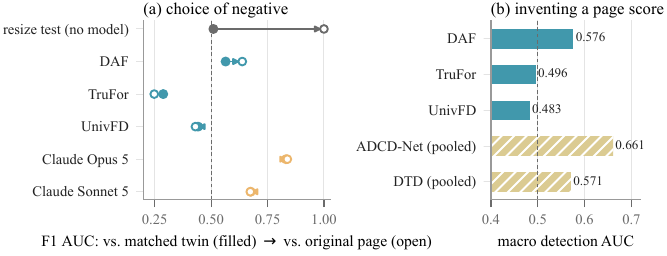}{0.66}
\arxivwidth{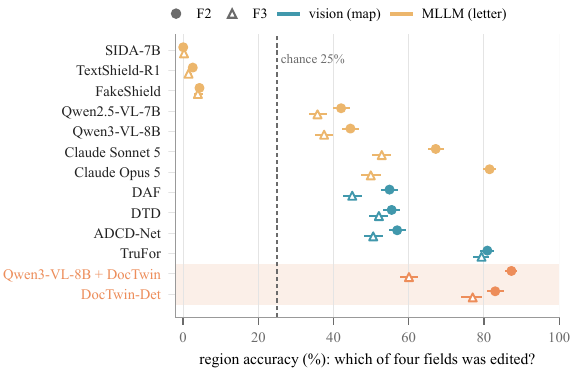}{0.7}
\arxivwidth{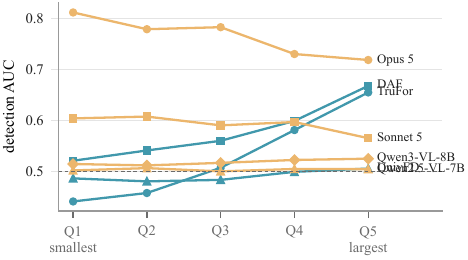}{0.55}
\arxivwidth{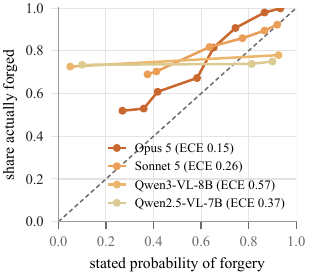}{0.42}

\renewcommand\Authfont{\centering\normalfont\bfseries\fontsize{11}{15}\selectfont}
\renewcommand\Affilfont{\centering\normalfont\fontsize{10}{15}\selectfont}
\newcommand{\afflogo}[2]{\raisebox{#2}{\includegraphics[height=1.5em]{#1}}}
\renewcommand{\TitleBoxLogo}{\includegraphics[width=1.5cm]{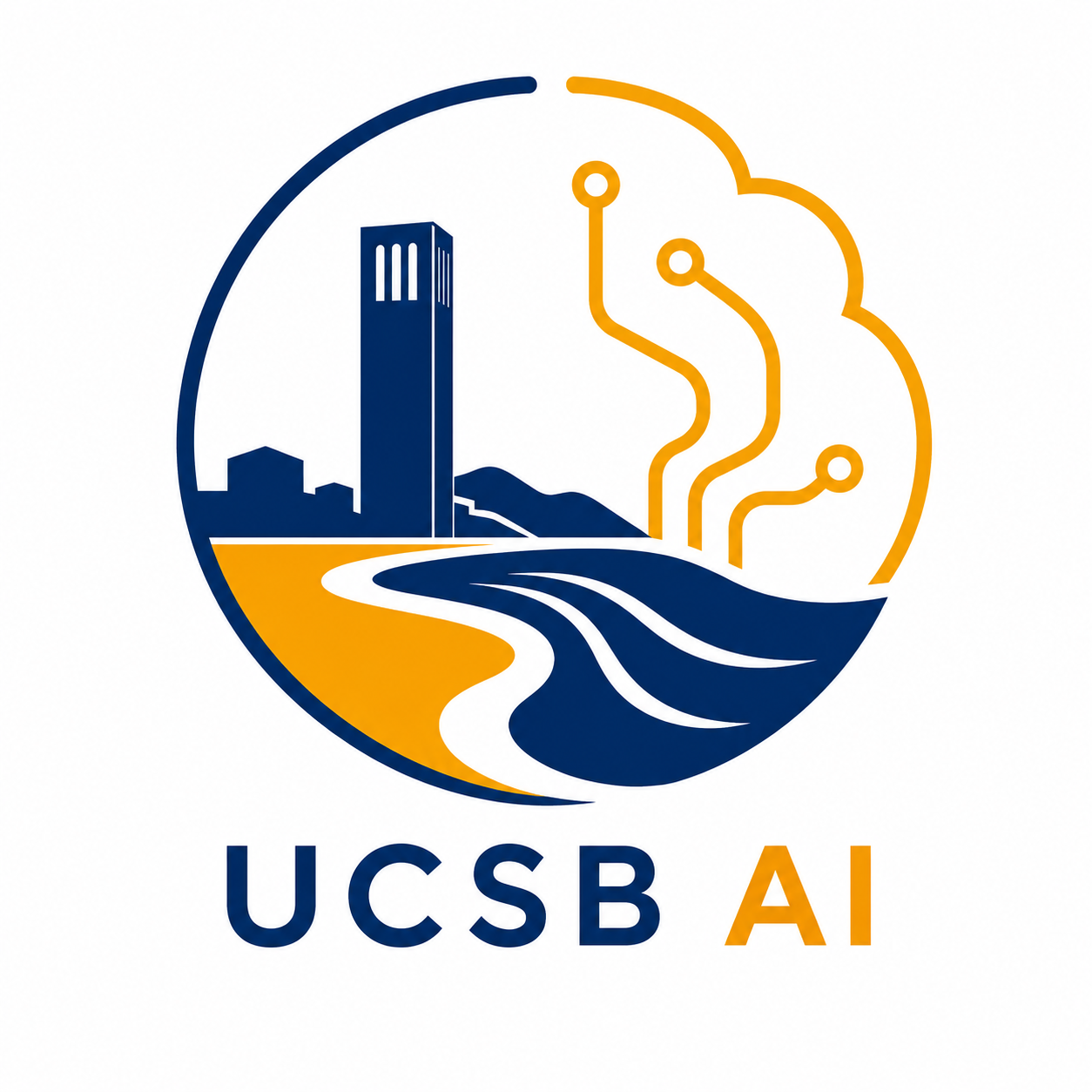}}

\title{\centering DocTwin: \\ A Paired, Factorized Dataset for Generative Document Forgery Detection}
\runningtitle{DocTwin: A Paired, Factorized Dataset for Generative Document Forgery Detection}

\author{%
    {\Authfont
    \textbf{Qianqi Yan}\textsuperscript{1} \quad
    \textbf{Richard Y. Chen}\textsuperscript{2} \quad
    \textbf{Chi Zhang}\textsuperscript{2} \quad
    \textbf{Daniel Cociorva}\textsuperscript{2} \quad
    \textbf{Xin Eric Wang}\textsuperscript{1}
    }\\
    {\Affilfont
    \textsuperscript{1} \afflogo{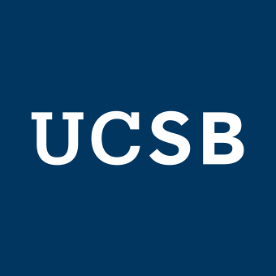}{-0.7ex} University of California, Santa Barbara \quad
    \textsuperscript{2} \raisebox{-0.45ex}{\includegraphics[height=1.05em]{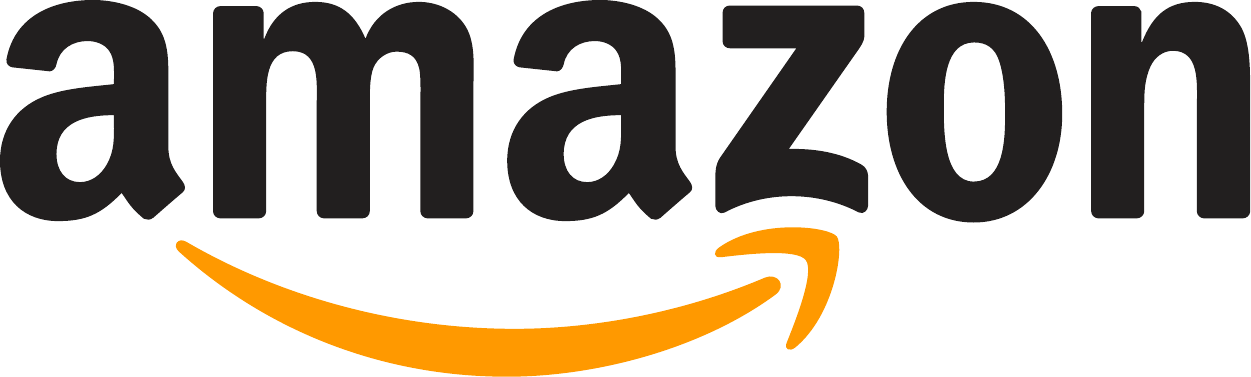}}\ Amazon
    }
}

\newcommand{\dtlinks}{%
  \textbf{Project Page:} \url{https://jackie-2000.github.io/doctwin.github.io/}\\[0.4ex]
  \textbf{Code:} \url{https://github.com/UCSB-AI/DocTwin}\\[0.4ex]
  \textbf{Data and Models:} \url{https://huggingface.co/datasets/rippleripple/DocTwin}}

\renewcommand{\abscontent}{%
  \noindent\parbox{\dimexpr\linewidth}{\absfont \theabstract}
  \vskip3mm\noindent{\absfont \dtlinks}}

\makeatletter
\providecommand\@LN[2]{}
\providecommand\@LN@column[1]{}
\makeatother

\begin{document}

\begin{abstract}
Generative AI has turned document forgery from a craft into a commodity: an amount, a date or a name can be rewritten in the page's own font while every other pixel stays untouched.
We argue that measuring forensics in the generative era requires \emph{twins}: a forged page that differs from a genuine page only by the edits.
We present \ours, a paired and factorized dataset and evaluation framework built on this principle with 32k/3.7k/7.6k train/val/test samples.
\ours spans six public corpora of receipts, invoices, multilingual forms and technical documents and three attack scopes, from one spliced field through coupled, semantically consistent edits to a whole regenerated page.
One unified evaluation harness asks state-of-the-art vision detectors, general MLLMs and forensics-tuned MLLMs the same questions on the same items: whether the page was altered and which field was, so the two model families can be compared directly on detection and localization.
Across twelve zero-shot models, generative document forgery is unsolved: vision detectors are near chance at the page level, and the strongest MLLM flags one genuine page in three.
Training on \ours lifts both families.
A compact vision detector trained on it reaches 0.87 AUC against 0.77 for the best zero-shot model Claude Opus 5, at a fifth of its false-alarm rate (6\% against 33\%); fine-tuning on the same pages lifts Qwen3-VL-8B from 41\% to 75\% localization accuracy, above every zero-shot MLLM.
As training data, \ours carries further than an existing generative training set: at equal size, a detector trained on \ours transfers to AIForge-Doc, an outside dataset forged with two unseen generators, while one trained on AIForge-Doc's own training split is at chance on \ours.
\end{abstract}

\maketitle

\section{Introduction}
\label{sec:intro}

\begin{figure*}[ht]
  \centering
  \includegraphics[width=\linewidth]{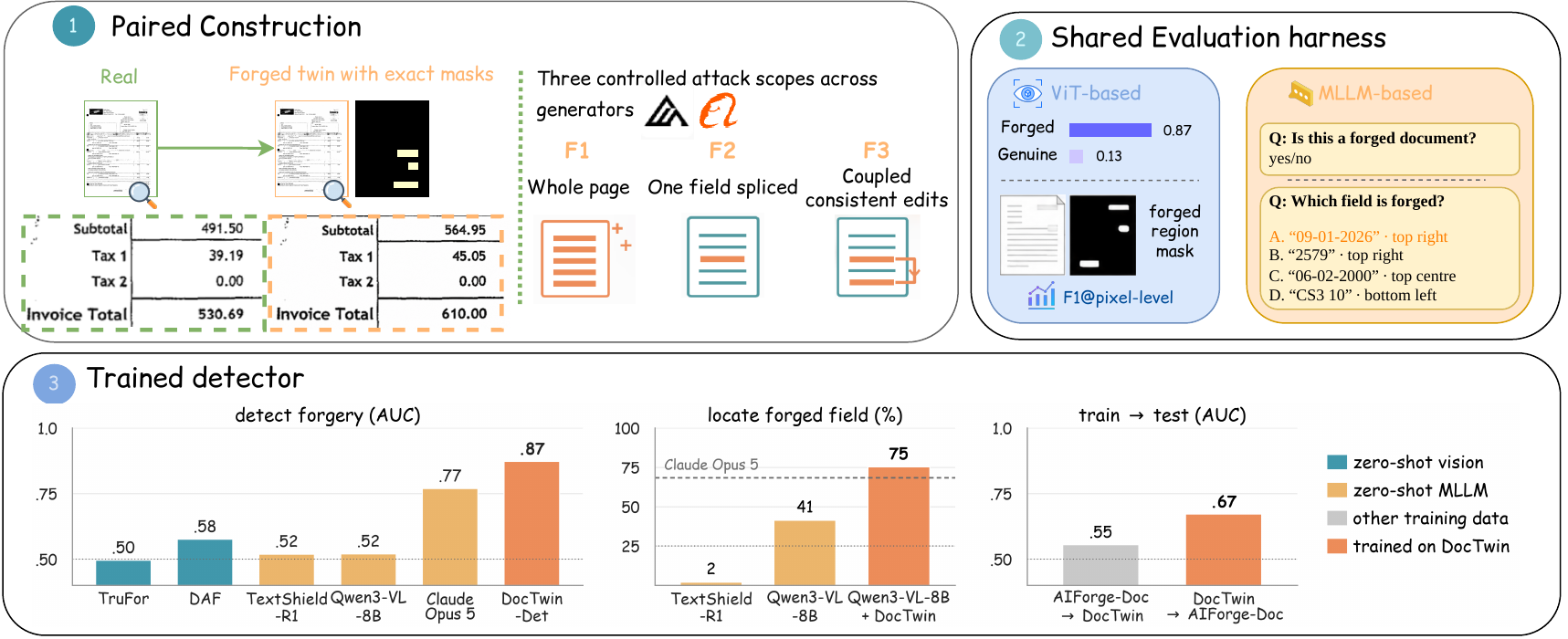}
  \caption{\textbf{Overview of DocTwin.} Paired construction creates forged twins of real documents under three controlled attack scopes: whole-page regeneration (F1), single-field splicing (F2), and semantically consistent coupled edits (F3). Frozen edit plans enable matched comparisons across generators, while localized splices provide exact edit masks and matched real negatives. A shared evaluation harness assesses vision detectors and multimodal LLMs on forgery detection and localization over the same samples. 
  Training on DocTwin lifts both model families: DocTwin-Det outperforms every zero-shot model in detection, and fine-tuning Qwen3-VL-8B on the same pages lifts its localization above Claude Opus 5 (dashed). 
  Training the same detector on the same amount of forgeries from one dataset and testing on the other shows that model trained on DocTwin transfers to AIForge-Doc, while trained on AIForge-Doc it is near chance on DocTwin.}
  \label{fig:teaser}
\end{figure*}

Documents are how institutions decide whom to pay, insure, admit and trust: an invoice approves a payment, a receipt backs an expense claim, a form verifies an identity.
Forging them used to take skill, since the forger had to copy glyphs, match fonts and hide the seams.
Generative image editors remove that barrier.
Instruction-driven editing has moved from research prototypes~\cite{brooks2023instructpix2pix,zhang2023magicbrush,sheynin2024emu} to open and commercial models~\cite{labs2025kontext,flux-2-klein-2026,bfl2026flux3,seedream2025,google2025geminiimage,openai2026gptimage2}, and rendering legible text, long a weakness of image generators, is now a target capability, including editing text in place in many languages~\cite{tuo2024anytext,wu2025qwenimage}.
A single instruction now rewrites a date, a total or a name in the page's own font, on its own background, and leaves every other pixel untouched; the same tools can redraw an entire page.
Such forgeries pass a visual check, and every new generator changes what they look like.
The shift already shows in fraud data: digital document forgeries in identity verification rose 244\% in one year and, for the first time, outnumbered physical counterfeits~\cite{entrust2024fraud}, and among fraudulent expense receipts flagged by one audit platform, the AI-generated share went from none in March 2025 to 71\% in May 2026~\cite{gaetano2026receipts}.

Two research communities have taken up the problem.
Document forensics has built pixel-level detectors~\cite{qu2023doctamper,wong2025adcdnet,qu2025daf} on top of general manipulation localizers~\cite{guillaro2023trufor}, and measures them with pixel F1 on datasets whose forgeries copy and paste glyphs~\cite{qu2023doctamper,yu2025fsts}.
Multimodal LLMs promise to detect, localize and explain forgeries in one answer, and forensics-tuned models now target tampered text~\cite{textshield2026} as well as photographs and faces~\cite{xu2025fakeshield,huang2025sida}; they are measured with answer accuracy and box IoU on their own benchmarks.
The two literatures share neither data nor metrics: to our knowledge no published benchmark scores a document detector such as DAF~\cite{qu2025daf} against a forensics-tuned MLLM such as TextShield-R1~\cite{textshield2026}, so a practitioner cannot tell which family to deploy, or whether either works on generative edits.
Benchmarks of generative document forgery have only begun to appear.
AIForge-Doc~\cite{wu2026aiforgedoc} edits numeric fields of financial receipts and forms, forging each page once with one tool, and asks a single MLLM for a yes/no and a free-text region; DOCFORGE-BENCH~\cite{zhao2026docforge} evaluates vision detectors only on older classical datasets.

Comparing models fairly on generative forgery is a measurement problem, and it requires data with four properties.
\emph{Paired:} the forged page must be compared with a genuine page that differs from it only by the edit; otherwise a model can win by noticing that forged and genuine pages come from different sources, resolutions or compressions.
\emph{Factorized:} to ask whether a detector survives a new generator, two generators must forge the same pages in the same way, so that the generator is the only thing that changes.
\emph{Varied:} a forger may change one field, several fields that must stay consistent, or redraw the whole page, and each leaves different traces.
\emph{Trainable:} a training set must be built and measured on the same footing.
Existing data has some of these properties but not all of them together (\cref{tab:compare}).

We introduce \textbf{\ours}, a dataset and evaluation framework built on one principle: every forgery is the \textbf{twin} of a real page (\cref{fig:teaser}).
A frozen plan fixes which field changes, its new value and the seed, and a generator renders it.
A spliced forgery is identical to its source page outside the edit, so its mask is exact by construction; a regenerated page is paired with its source passed through the same resize.
Every forgery thus has a matched negative, and because the plans are frozen, the generator and the attack scope become controlled variables.
The principle does not depend on any particular generator: a new generator joins by rendering the same plans, and its results are directly comparable with all earlier ones, so the benchmark can follow generative editing as it evolves.
Two generators, FLUX.2-klein~\cite{flux-2-klein-2026} and Qwen-Image-Edit~\cite{wu2025qwenimage}, render three attack scopes from six public corpora of receipts, invoices, forms in seven languages and technical documents: splicing one field, splicing two to four semantically consistent fields, and regenerating the whole page.
The edited fields cover amounts, dates, identifiers, names, addresses and free text.
Training and validation sets are built the same way from the corpora's training splits, with FLUX.2-klein only, so that Qwen-Image-Edit stays a held-out generator.
In all, \ours holds 43,365 images, 27,314 of them forgeries, each stored with its genuine twin: 7,624 in the test set, \oursbench, and 32,015 and 3,726 in the training and validation splits of \ourstrain.

On top of the data we define one evaluation protocol for both model families, so that their results are directly comparable.
Every model is asked the same two questions on the same images: was the page altered, and which of the candidate fields was edited?
The second question is a multiple choice that an MLLM answers in words and a vision detector answers through its localization map, so localization is scored identically for both families, not only for models that draw masks.
Detection AUC ranks each forgery against its own twin, which removes the source, resolution and compression shortcuts.

\begin{table*}[ht]
  \centering
  \footnotesize
  \setlength{\tabcolsep}{2.4pt}
  \begin{tabular}{@{}llccccccccc@{}}
    \toprule
    & & & \multicolumn{2}{c}{Forgery} & \multicolumn{3}{c}{Attack scope} & \multicolumn{3}{c}{Evaluation and training} \\
    \cmidrule(lr){4-5}\cmidrule(lr){6-8}\cmidrule(l){9-11}
    Dataset & Documents & Forged imgs. & Gen. & \#Generator & One field & Coupled & Page & Twin neg. & Train & MLLMs \\
    \midrule
    DocTamper~\cite{qu2023doctamper} & scanned docs (zh, en) & 170k & \xmark & 0 & \cmark & \xmark & \xmark & \xmark & \cmark & \xmark \\
    FSTS~\cite{yu2025fsts} & text images & 57k & \xmark & 0 & \cmark & \xmark & \xmark & \xmark & \cmark & \xmark \\
    DAF~\cite{qu2025daf} & scene text & 1,980 & \cmark & 8 & \cmark & \xmark & \xmark & \xmark & \cmark & \xmark \\
    TextShield-R1~\cite{textshield2026} & \makecell[l]{docs, scene text, IDs\\(16 languages)} & 46k & \cmark & 7 & \cmark & \xmark & \xmark & \xmark & \cmark & \cmark \\
    DOCFORGE-BENCH~\cite{zhao2026docforge} & 8 existing sets & 7,844 eval. & \xmark & 0 & \cmark & \xmark & \xmark & \xmark & \xmark & \xmark \\
    AIForge-Doc~\cite{wu2026aiforgedoc} & receipts, forms & 4,061 & \cmark & 2 & \cmark & \xmark & \xmark & \xmark & \cmark & \cmark \\
    \midrule
    \textbf{\ours (ours)} & \makecell[l]{receipts, invoices, forms\\(7 languages), technical} & \makecell{27,314\\(43,365 with twins)} & \cmark & 2 & \cmark & \cmark & \cmark & \cmark & \cmark & \cmark \\
    \bottomrule
  \end{tabular}
  \caption{\textbf{\ours next to existing tampered-text and document-forgery data.} \emph{Forged imgs.}: forged images over all released splits, genuine images not counted. \emph{Gen.}: forgeries made by an image generator rather than by copying glyphs. \emph{Coupled}: several fields changed together with semantically consistent values. \emph{Page}: the whole page regenerated. \emph{Twin neg.}: each forgery is scored against a genuine page that differs from it only by the edit. \emph{MLLMs}: MLLMs evaluated on the same items as vision detectors.}
  \label{tab:compare}
\end{table*}

Our contributions are as follows:
\begin{itemize}[leftmargin=12pt,itemsep=1pt,topsep=2pt]
  \item \textbf{The twin principle} for benchmarking generative forensics: forgeries rendered from frozen plans as twins of real pages, which makes masks exact, gives every forgery a matched negative and turns the generator, the attack scope and the page into controlled variables that new generators can extend.
  \item \textbf{\ours}, to our knowledge the first paired and factorized dataset for generative document forgery: two generators, three attack scopes and six corpora, with 27,314 forgeries and their genuine twins in 43,365 images, including a training set built the same way as the test set.
  \item \textbf{A unified evaluation harness} that, to our knowledge for the first time, scores document vision detectors, general MLLMs and forensics-tuned MLLMs on the same items with the same threshold-free detection and localization metrics. We benchmarked twelve zero-shot models and two models trained on \ours, yielding three major findings:
  (i)~Zero-shot, generative document forgery is unsolved: vision detectors are near chance at the page level, and the strongest MLLM, Claude Opus~5, flags one genuine page in three.
  (ii)~Training on \ours lifts both families: a compact detector reaches 0.87 AUC against Opus~5's 0.77 at a fifth of its false-alarm rate, and fine-tuning lifts Qwen3-VL-8B from 41\% to 75\% localization accuracy, above every zero-shot MLLM.
  (iii)~\ours is better training data, not only more of it: at equal size, a detector trained on \ourstrain transfers to AIForge-Doc (0.67 AUC), while one trained on AIForge-Doc's own training split is at chance on \oursbench (0.55 AUC).
\end{itemize}

\section{Related Work}
\label{sec:related}

\paragraph{Document and text tampering.}
Document forensics grew up on classical edits.
DocTamper~\cite{qu2023doctamper} established tampered-text localization with copy-move, splicing and insertion with no genuine pages.
Later work synthesizes edits with deep networks, from print-and-scan attacks~\cite{zhao2021docattack} and text addition, removal and replacement~\cite{okamoto2023fdvied} to logged human editing operations~\cite{yu2025fsts} and a similarity-guided pipeline~\cite{tdoc2026}; the last two compare training sets built from the same source images, a protocol we follow for generative edits.
Detectors range from document-specific networks~\cite{qu2023doctamper,wong2025adcdnet} to general manipulation localizers~\cite{guillaro2023trufor} and detectors of AI-generated images~\cite{ojha2023univfd,wang2023dire}.
DAF~\cite{qu2025daf} brings tampered scene text into the generative era with edits from eight editing models.

\paragraph{Generative editing and document forgery.}
Instruction-driven editing~\cite{brooks2023instructpix2pix,zhang2023magicbrush,sheynin2024emu} and in-place text rendering~\cite{tuo2024anytext} now ship in open and commercial models~\cite{labs2025kontext,flux2,flux-2-klein-2026,bfl2026flux3,wu2025qwenimage,seedream2025,google2025geminiimage,openai2026gptimage2}.
Benchmarks for the resulting forgeries have only begun to appear.
AIForge-Doc~\cite{wu2026aiforgedoc} inpaints numeric fields in receipts and forms with two commercial tools, shows that existing detectors collapse, and now ships a training split; a follow-up finds that GPT-Image-2 cannot recognize its own forged documents~\cite{wu2026forgerjudge}.
DOCFORGE-BENCH~\cite{zhao2026docforge} evaluates fourteen detectors zero-shot on eight pre-generative datasets and shows that pixel F1 at a fixed threshold is badly calibrated.
In both, each page is forged once, by one tool and in one way, so the tool, the attack and the page cannot be separated (\cref{tab:compare}).
\ours brings pairing to documents and adds frozen plans that several generators render, three attack scopes each with a matched negative, and a training set built the same way as the test set.

\paragraph{MLLMs as forensic analysts.}
General MLLMs~\cite{bai2025qwen25vl,bai2025qwen3vl,sonnet5, opus5} have been tested on document fraud~\cite{liang2025mllmdoc}.
Forensics-tuned MLLMs detect, localize and explain manipulations in natural images~\cite{xu2025fakeshield,huang2025sida,zhang2024forgerygpt,kang2025legion} and text images~\cite{qu2024textsleuth,textshield2026}, and benchmarks score them with binary and multiple-choice questions~\cite{shield2024} or with detection, reasoning and localization together~\cite{zhang2026aegis}.
These models are evaluated on their own with answer accuracy and box IoU, apart from vision detectors.

\section{The \ours Dataset}
\label{sec:method}

\begin{figure}[t]
  \includegraphics[width=\linewidth]{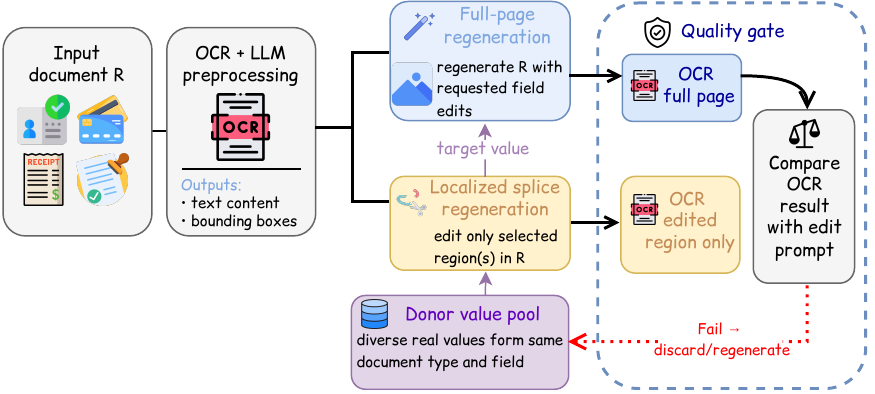}
  \caption{\textbf{How a \ours forgery is made.} Everything that decides \emph{what} changes is written once and frozen; only \emph{how the pixels are made} varies. This is what lets a generator swap stay a generator swap.}
  \label{fig:pipeline}
\end{figure}

\ours is built in three steps (\cref{fig:pipeline}): real pages are turned into edit plans (\cref{sec:plans}), each generator renders the same plans under three attack scopes (\cref{sec:scopes}), and every render is checked by OCR before it is kept.
The same pipeline produces the test set, \oursbench, and the training set, \ourstrain (\cref{tab:stats}).

\subsection{The twin principle}
\label{sec:twin}

A generative forger changes the value of one field and leaves everything else alone.
We build forgeries the same way and keep the original.
Each forgery is the \emph{twin} of a real page: the two are identical except inside the edit.
Two things follow.
First, the tamper mask is not annotated; it is the edit region, exact by construction.
Second, every forgery has a negative that differs from it only by the forgery, so a detector cannot win by recognizing where a page came from.

We separate the \textit{plan} from the \textit{render}.
A plan fixes the target field and its new value.
A render is one generator's attempt at that plan.
Plans and splits are written once, thus a second generator renders the same pages, the same fields and the same values as the first, and any difference between them is the generator's.
We call this property \emph{factorized}: generator, attack scope and document source vary one at a time.

\subsection{From real pages to plans}
\label{sec:plans}

\paragraph{Sources.}
We use the test splits of six public corpora that cover four document families: receipts (CORD~\cite{park2019cord}, SROIE~\cite{huang2019sroie}, WildReceipt~\cite{sun2021wildreceipt}), business documents (DocILE~\cite{simsa2023docile}), filled-in forms in seven languages (XFUND~\cite{xu2022xfund}), and patent and datasheet pages (Ghega~\cite{medvet2011ghega}).
Training data comes from the training splits of DocILE, CORD, XFUND and WildReceipt and is deduplicated against every test page by SHA-256 and perceptual hash.

\paragraph{Fields and values.}
OCR gives the line geometry; Qwen-3VL-30B~\citep{bai2025qwen3vl} reads the OCR labels to determine which lines are editable fields and what type of value they hold (amount, date, name, ID, \dots).
The edit unit is one OCR line.
A donor pool, built separately for each split, supplies replacement values of the same type and format, so a date becomes another plausible date from the same field of another authentic document.

\paragraph{Two plan families.}
Family A edits one field with a scripted plan.
Family B edits multiple fields that must stay semantically consistent, and an LLM writes and verifies the plan: if a line amount changes, the subtotal, tax and total follow.
Family B models a forger who checks the arithmetic and semantics.

\subsection{Three attack scopes}
\label{sec:scopes}

\begin{description}[leftmargin=0pt,itemsep=1pt,topsep=2pt]
    \item[\Fone, regenerate the page (family A).] The generator redraws the whole page with the one value changed. There is no seam, and every pixel differs from the original.
    \item[\Ftwo, splice one field (family A).] Crop the target line tightly, ask the generator to rewrite the value in the same style, and paste the crop back. Outside the crop the page is bit-identical to the original.
    \item[\Fthree, splice coupled fields (family B).] The same, for multiple fields with consistent values. 
\end{description}

\begin{figure}[t]
  \centering
  \includegraphics[width=0.8\linewidth]{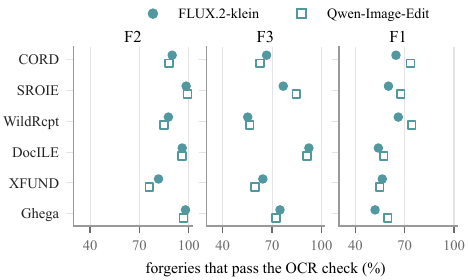}
  \caption{\textbf{Share of planned forgeries that pass the OCR check}, per corpus, attack scope and generator. The two generators pass on nearly the same pages, so most pages carry a matched pair of forgeries.}
  \label{fig:data}
\end{figure}

Every rendered forgery is read back by OCR and kept only if it shows the planned value (\cref{fig:data}). \Cref{tab:stats} gives the size of each split.

\begin{table}[h]
  \centering
  \footnotesize
  \setlength{\tabcolsep}{2.6pt}
  \resizebox{\linewidth}{!}{%
  \begin{tabular}{@{}lrrrrrrr@{}}
    \toprule
    & & \multicolumn{3}{c}{Forgeries} & \multicolumn{2}{c}{Genuine twins} & \\
    \cmidrule(lr){3-5}\cmidrule(lr){6-7}
    Set & Pages & \Ftwo & \Fthree & \Fone & Orig. & Resized & Images \\
    \midrule
    \oursbench & 1,349 & 2,462 & 1,948 & 1,205 & 1,290 & 719 & 7,624 \\
    \quad FLUX.2-klein & & 1,243 & 975 & 580 & & & \\
    \quad Qwen-Image-Edit & & 1,219 & 973 & 625 & & & \\
    \ourstrain (train) & 8,139 & 8,019 & 6,968 & 4,449 & 8,130 & 4,449 & 32,015 \\
    \ourstrain (val.) & 944 & 928 & 814 & 521 & 942 & 521 & 3,726 \\
    \midrule
    All & 10,432 & 11,409 & 9,730 & 6,175 & 10,362 & 5,689 & 43,365 \\
    \bottomrule
  \end{tabular}}
  \caption{\textbf{\ours statistics}. \oursbench is rendered by two generators, \ourstrain by FLUX.2-klein only. Each forgery is stored with its genuine twin: the untouched original for \Ftwo and \Fthree (shared by a page's forgeries), and the resized original for \Fone.}
  \label{tab:stats}
\end{table}

\section{Experiments}

\begin{table*}[t]
  \centering
  \small
  \setlength{\tabcolsep}{4.4pt}
  \begin{tabular}{@{}lccccccccc@{}}
    \toprule
    & \multicolumn{4}{c}{Detection AUC} & \multicolumn{2}{c}{Own decision} & \multicolumn{3}{c}{Localization acc.\ (\%)} \\
    \cmidrule(lr){2-5}\cmidrule(lr){6-7}\cmidrule(l){8-10}
    Model & \Fone & \Ftwo & \Fthree & Avg & BA & FAR & \Ftwo & \Fthree & All \\
    \midrule
\rowcolor{gray!12}\multicolumn{10}{@{}l}{\emph{Vision detectors (zero-shot)}} \\
UnivFD~\cite{ojha2023univfd} & .443 & .501 & .506 & .483 & -- & -- & \multicolumn{3}{c}{\emph{detection only}} \\
TruFor~\cite{guillaro2023trufor} & .287 & .586 & .615 & .496 & -- & -- & 80.9 & \textbf{79.3} & \underline{80.2} \\
DAF~\cite{qu2025daf} & .564 & .580 & .584 & .576 & -- & -- & 54.9 & 45.0 & 50.5 \\
DTD~\cite{qu2023doctamper} & \multicolumn{6}{c}{\emph{localization only}} & 55.5 & 52.1 & 54.0 \\
ADCD-Net~\cite{wong2025adcdnet} & \multicolumn{6}{c}{\emph{localization only}} & 56.9 & 50.5 & 54.1 \\
\rowcolor{gray!12}\multicolumn{10}{@{}l}{\emph{Open MLLMs (zero-shot)}} \\
Qwen2.5-VL-7B~\cite{bai2025qwen25vl} & .500 & .504 & .505 & .503 & .501 & .460 & 42.0 & 35.7 & 39.3 \\
Qwen3-VL-8B~\cite{bai2025qwen3vl} & .534 & .516 & .510 & .520 & .520 & .165 & 44.5 & 37.5 & 41.4 \\
SIDA-7B~\cite{huang2025sida} & .477 & .506 & .509 & .498 & .499 & .006 & 0.0 & 0.3 & 0.1 \\
FakeShield~\cite{xu2025fakeshield} & .496 & .501 & .505 & .500 & .500 & .207 & 4.4 & 3.9 & 4.2 \\
TextShield-R1~\cite{textshield2026} & .522 & .514 & .522 & .519 & .519 & .197 & 2.6 & 1.5 & 2.1 \\
\rowcolor{gray!12}\multicolumn{10}{@{}l}{\emph{API MLLMs (zero-shot)}} \\
Claude Sonnet 5~\cite{sonnet5} & .675 & .598 & .540 & .605 & .583 & .163 & 67.2 & 52.8 & 61.0 \\
Claude Opus 5~\cite{opus5} & \underline{.832} & \underline{.787} & \underline{.687} & \underline{.769} & \underline{.700} & .326 & 81.5 & 49.9 & 68.4 \\
\rowcolor{gray!12}\multicolumn{10}{@{}l}{\emph{Trained on \ourstrain (FLUX.2-klein only)}} \\
\oursvl & .652 & .692 & .640 & .661 & .661 & .104 & \textbf{87.3} & 60.1 & 75.3 \\
\textbf{\oursdet}$^\ast$ & \textbf{.978} & \textbf{.806} & \textbf{.835} & \textbf{.873} & \textbf{.813} & .061 & \underline{83.0} & \underline{77.0} & \textbf{80.4} \\
    \bottomrule
  \end{tabular}
  \caption{\textbf{Main results on \oursbench.} \emph{Detection AUC}: each forgery against its own matched negative. \emph{Own decision}: balanced accuracy (BA) and false-alarm rate on genuine pages (FAR) at the model's own decision: an MLLM's yes/no, a trained detector's training threshold of 0.5. \emph{Localization}: choose the edited field. -- : not defined for the model, zero-shot vision detectors have no threshold of their own. Bold / underline: best / second best per column. $^\ast$\,Mean of three training seeds (s.d.\ 0.005 on Avg AUC, 0.6 points on localization).}
  \label{tab:main}
\end{table*}

\subsection{Evaluation Protocol}
\label{sec:protocol}

\paragraph{Models.}
\textbf{Vision:} UnivFD~\cite{ojha2023univfd} (generated-image detector), TruFor~\cite{guillaro2023trufor} (general image forensics), DTD~\cite{qu2023doctamper} and ADCD-Net~\cite{wong2025adcdnet} (document tampering), and DAF~\cite{qu2025daf} (tampered text, trained on generative edits).
\textbf{MLLMs:} Claude Opus~5~\cite{opus5} and Claude Sonnet~5~\cite{sonnet5}, Qwen2.5-VL-7B~\cite{bai2025qwen25vl} and Qwen3-VL-8B~\cite{bai2025qwen3vl}, and three forensics-tuned models, SIDA-7B~\cite{huang2025sida} and FakeShield~\cite{xu2025fakeshield} (photographs and faces) and TextShield-R1~\cite{textshield2026} (tampered text).
DTD and ADCD-Net have no detection head and are read on localization only; FakeShield and TextShield-R1 give a class without a confidence, and a forensics-tuned model's box or mask picks the option it covers most (no box counts as wrong).
All are used zero-shot with the authors' weights; the two models we train on \ourstrain are introduced with their results (\cref{sec:train}).

\paragraph{Ground truth and metrics.}
Twins give every forgery an exact negative and an exact edited region, so both families can be asked the same two questions on the same images.
\emph{Detection}: was a field altered?
Vision detectors answer with an image score, MLLMs with \texttt{yes}/\texttt{no} and a 0--100 confidence.
We report AUC per attack scope $\times$ generator cell, each forgery ranked against its own twin; the headline averages the six cells, and models that decide also get balanced accuracy and false-alarm rate.
\emph{Localization}: which field was altered?
The known edited line and three unedited fields of the same page, matched on value type, format, position and glyph height, form a four-way choice that an MLLM answers with a letter and a vision detector with its map, so both are scored by accuracy.
Both metrics are threshold-free, unlike pixel F1 at a fixed threshold, which is badly calibrated on documents~\cite{zhao2026docforge}.

\subsection{Main Results}
\label{sec:exp}

\Cref{tab:main} compares the performance of twelve zero-shot models and two models trained on \ourstrain, which holds FLUX.2-klein forgeries only.

\textsc{\oursdet} is an EfficientNet-B0~\cite{Tan2019EfficientNetRM} with a detection and a mask head, trained on 512\,px inputs in bf16 for up to 40 epochs with early stopping on the validation split (three seeds).

\textsc{\oursvl} is Qwen3-VL-8B~\cite{bai2025qwen3vl} fine-tuned with LoRA (rank 32, $\alpha$ 64, all linear layers including the vision tower) for one epoch (2,493 steps on four B200 GPUs), with the evaluation's own prompts as training questions.

\begin{figure*}[t]
  \centering
  \includegraphics[width=\textwidth]{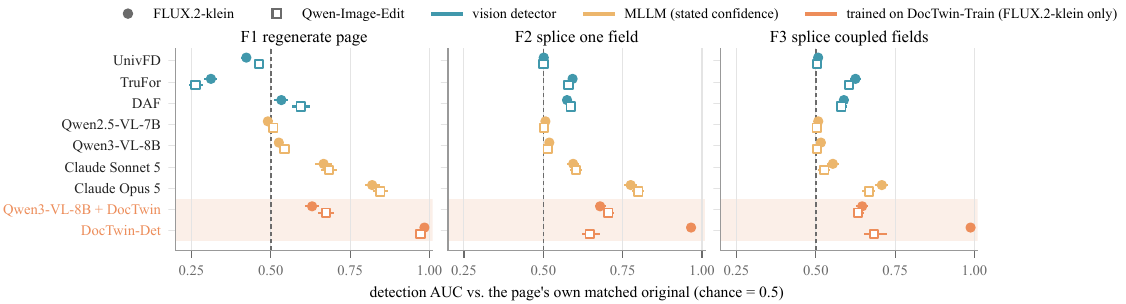}
  \caption{\textbf{Detection by attack scope and generator}. Zero-shot vision detectors fall below chance on page regeneration (\Fone), where MLLMs are strongest; MLLMs are weakest on coupled edits (\Fthree). Filled and open markers (two generators) almost coincide for every zero-shot model. Shaded rows are trained on \ourstrain, which holds FLUX.2-klein forgeries only: \oursdet is near ceiling on that generator and drops on spliced fields from the held-out one. For \oursdet the interval spans the bootstrap intervals of three seeds.}
  \label{fig:detect}
\end{figure*}

\begin{figure}[t]
  \centering
  \includegraphics[width=0.8\linewidth]{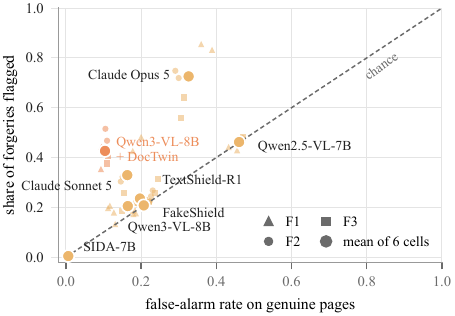}
  \caption{\textbf{What MLLMs decide.} Each model's own yes/no: share of forgeries flagged against false-alarm rate on genuine pages. Fine-tuning on \ourstrain (orange) moves Qwen3-VL-8B off the chance line at a false-alarm rate of 10\%.}
  \label{fig:decision}
\end{figure}

\paragraph{Zero-shot, generative document forgery is unsolved.}
At the page level every zero-shot vision detector is near chance, including UnivFD, which is built for fully generated images and does not expect one generated line inside a real page.
The open MLLMs are at chance too, whether AUC is computed from a probability, a stated confidence or a yes/no answer, and forensic tuning does not help: models tuned on photographs and faces stay on the chance line, and TextShield-R1, tuned for tampered text, barely improves on its base model.
Only Claude Opus~5 separates forgeries from genuine pages, and it does so by flagging one genuine page in three (\cref{fig:decision}).

\paragraph{Finding the field is not deciding the page.}
TruFor localizes the edited field better than any other zero-shot model while its page score is at chance: its map points at the right field but fires on almost every genuine page.
The forensics-tuned MLLMs show the opposite failure, a decision without a usable region, since they seldom draw a box.
Because every model answers both questions on the same items, the two failures appear side by side.

A regenerated page (\Fone) has no seam: zero-shot vision detectors fall below chance on it, while MLLMs, which read the page, are strongest there (\cref{fig:detect}).
Coupled edits (\Fthree) are the reverse: when the arithmetic still adds up, reading no longer exposes the edit, and MLLMs are weakest in both detection and localization.

\subsection{Learning from Twins}
\label{sec:train}

\paragraph{A compact detector trained on \ours outperforms every zero-shot model.}
\oursdet reaches an average AUC of 0.873 against 0.576 for the best zero-shot vision detector and 0.769 for Opus~5 (\cref{tab:main}).
Its mask also improves pixel localization: the best pixel F1 over thresholds is 0.574, against 0.398 for TruFor, the strongest zero-shot map.

\paragraph{Fine-tuning teaches an open MLLM to localize.}
\oursvl goes from 41.4\% to 75.3\% localization after one epoch on \ourstrain, above every zero-shot MLLM including Opus~5 (68.4\%); one spliced field reaches 87.3\%, coupled edits 60.1\%.
Detection rises from 0.520 to 0.661 AUC.
The fine-tuned MLLM is conservative (\cref{fig:decision}): it flags 35--52\% of forgeries and 10\% of genuine pages.

\begin{figure*}[t]
  \centering
  \includegraphics[width=\textwidth]{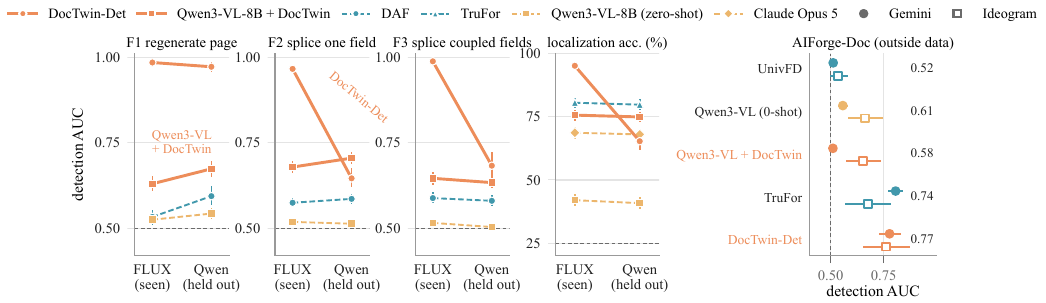}
  \caption{\textbf{Seen generator, held-out generator, outside dataset.} Both trained models (solid, orange) saw only FLUX.2-klein; Qwen-Image-Edit renders the same plans on the same pages, so each line changes only the generator. \oursdet keeps its detection on regenerated pages (\Fone) but loses about 0.3 AUC on spliced fields (\Ftwo, \Fthree) and 30 points of localization; the fine-tuned MLLM loses almost nothing. Zero-shot references dashed. Right: detection on the AIForge-Doc~\cite{wu2026aiforgedoc} pairs with two generators no model here was trained on.}
  \label{fig:transfer}
\end{figure*}

\paragraph{Twins expose a generator gap.}
Since both generators render the same plans, the change from FLUX.2-klein to Qwen-Image-Edit is a controlled swap (\cref{fig:transfer}).
On the generator it saw, \oursdet reaches 0.97--0.99 AUC in every scope.
On the held-out generator it keeps 0.97 on regenerated pages but drops to 0.65 on one spliced field and 0.68 on coupled fields, and its localization falls from 95.2\% to 65.4\%.
Regeneration seems to leave traces that both generators share; a spliced line is small, and its traces are generator-specific.

The averaged localization in \cref{tab:main} hides the gap: \oursdet's 80.4\% ties TruFor's 80.2\%, but TruFor is the same on both generators (80.6\% and 79.8\%) while \oursdet is 95\% and 65\%.
The fine-tuned MLLM shows no gap: 75.7\% and 75.0\% localization, and its detection AUC on the held-out generator is higher on two scopes and 0.01 lower on the third.

\begin{figure}[h]
  \centering
  \includegraphics[width=\linewidth]{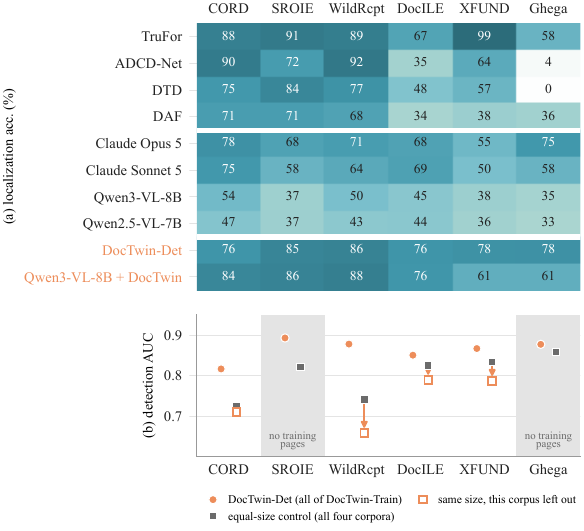}
  \caption{\textbf{By document source.} (a) Localization accuracy (\%): zero-shot vision maps (top) depend strongly on the corpus, MLLMs (middle) less, and the models trained on \ourstrain (bottom, orange) are the most even. (b) \oursdet's detection AUC per corpus (circles), and the leave-one-corpus-out study at equal training size: a control trained on all four training corpora (squares) against a run without that corpus (open squares). Leaving a corpus out costs 0.02--0.08; SROIE and Ghega (shaded) are unseen by every run.}
  \label{fig:corpus}
\end{figure}

\paragraph{The document matters more than the model, and training evens it out.}
Zero-shot localization maps swing by up to 89 points between corpora (\cref{fig:corpus}a).
The two models trained on \ourstrain are the most even, including on SROIE and Ghega, which contribute no training pages.
On these two \oursdet reaches a pooled detection AUC of 0.89 and 0.88, within the range of the four training corpora (0.82--0.88), and finds the edited field on 85\% and 78\% of items, where DTD finds it on 84\% and 0.5\%.

A leave-one-corpus-out study isolates the source (\cref{fig:corpus}b): we retrain \oursdet four times at the same number of training pages, each time without one training corpus, and compare its AUC on that corpus with a control trained on the same number of pages from all four.
An unseen source costs 0.02 on CORD (0.711 against 0.726), 0.04 on DocILE (0.789 against 0.825), 0.05 on XFUND (0.787 against 0.834) and 0.08 on WildReceipt (0.658 against 0.741).
A new document source thus costs far less than a new generator does on spliced fields (about 0.3, above): for this detector, the generator, not the document, is the axis that limits transfer, and only a dataset that varies both independently can show it.

\subsection{Training transfers to an unseen dataset.}

Each detector does well on data built like its own training set (0.928 on AIForge-Doc for the AIForge-trained one, 0.816 on \oursbench for ours), so the in-distribution numbers do not separate the datasets; the cross-dataset numbers do.

AIForge-Doc~\cite{wu2026aiforgedoc} was built with two unseen generators, Gemini~2.5 Flash Image and Ideogram~v2.
\oursdet reaches 0.77 AUC, against 0.74 for TruFor, 0.61 for zero-shot Qwen3-VL-8B and 0.52 for UnivFD (\cref{fig:transfer}, right).
This is above its 0.65--0.68 on held-out Qwen-Image-Edit splices of \oursbench: unseen generators are not equally hard, and the held-out cell of \ours is the harder one.

AIForge-Doc also ships a training split, so the two datasets can be compared as training data.
We train the same detector, with the same settings, on 1,864 forgeries from each, and on half of each (\cref{tab:recipe}).
Trained on \ours, the detector reaches 0.672 on AIForge-Doc, whose generators, edit style and genuine pages it never saw.
Trained on AIForge-Doc, it is at chance on \oursbench (0.555), in every cell, including single spliced fields like its own training edits (0.560 and 0.535).
It also finds the edited field on only 37.4\% of items, against 67.1\% when trained on \ours.

\begin{table}[t]
  \centering
  \scriptsize
  \setlength{\tabcolsep}{2.6pt}
  \begin{tabular}{@{}lcccccc@{}}
    \toprule
    & \multicolumn{3}{c}{Detection AUC} & \multicolumn{2}{c}{Flagged genuine (\%)} & Loc. \\
    \cmidrule(lr){2-4}\cmidrule(lr){5-6}\cmidrule(l){7-7}
    Training data & Avg & Held-out & AIForge & Untouched & Resized & (\%) \\
    \midrule
\rowcolor{gray!12}\multicolumn{7}{@{}l}{\emph{Same detector, same size (1,864 forgeries), different training data}} \\
AIForge-Doc-train & .555 & .529 & \textit{.928} & 5.7 & 6.8 & 37.4 \\
\ourstrain & \textit{.816} & \textit{.578} & .672 & 10.2 & 7.1 & 67.1 \\
half and half & .768 & .552 & .891 & 5.3 & 4.7 & 60.8 \\
\rowcolor{gray!12}\multicolumn{7}{@{}l}{\emph{All of \ourstrain, one part of the recipe switched off}} \\
\oursdet (full recipe)$^\ast$ & .873 & .665 & .769 & 6.8 & 4.5 & 80.4 \\
\quad matched negatives off & .860 & .633 & .757 & 10.9 & 11.5 & 79.8 \\
\quad OCR check off & .885 & .687 & .747 & 5.5 & 3.1 & 82.3 \\
\rowcolor{gray!12}\multicolumn{7}{@{}l}{\emph{Half of the pages of \ourstrain}} \\
\quad twin negatives & .837 & .584 & .713 & 9.9 & 5.1 & 75.6 \\
\quad negatives from other pages & .829 & .600 & .691 & 14.0 & 10.0 & 73.3 \\
    \bottomrule
  \end{tabular}
  \caption{\textbf{What the training data teaches.} One detector (\oursdet's architecture and settings), trained on different data; one seed per row except the full recipe. \emph{Top}: AIForge-Doc's own training split against an equally sized sample of \ourstrain; \emph{Middle and bottom}: one part of our recipe switched off at the same training size. \emph{Avg}: \oursbench; \emph{Held-out}: spliced fields (\Ftwo, \Fthree) from the held-out generator.}
  \label{tab:recipe}
\end{table}

\begin{figure}[b]
  \centering
  \includegraphics[width=\linewidth]{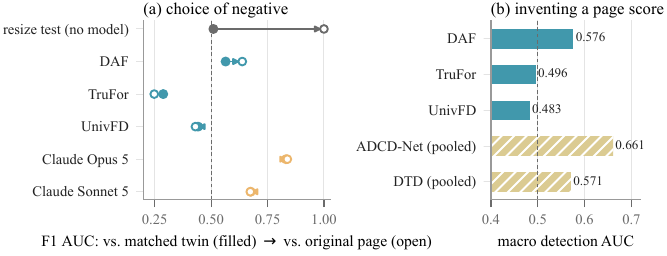}
  \caption{\textbf{Two shortcuts the protocol avoids.} (a) Scoring \Fone against the original page instead of its resized twin: a no-model resize test goes from chance to perfect, and DAF gains 0.07. (b) Turning a map into a page score by its maximum would rank ADCD-Net first among zero-shot vision detectors with a number that is our choice, not the model's.}
  \label{fig:protocol}
\end{figure}

\subsubsection{What the twins change}
\label{sec:design}

\paragraph{In evaluation.}
Without twins, shortcuts decide the ranking (\cref{fig:protocol}).
Scoring \Fone forgeries against untouched pages lets a test that knows nothing about forgery win outright (AUC 1.000 instead of 0.510) and flatters some detectors more than others (DAF $+0.07$).
Turning a tamper map into a page score by its maximum would put ADCD-Net above every detector with its own detection head, with a number that is our choice, not the model's.
Filling failed inferences with a neutral score would bias exactly the cells where a model struggles: three quarters of Opus~5's 187 failed calls are on forgeries.

\paragraph{In training.}
Switching off one part of the recipe at a time, at the same training size (\cref{tab:recipe}), shows that twin negatives teach what genuine looks like.
Training against untouched originals instead of resized twins, or against negatives from other pages instead of each forgery's own twin, makes \oursdet flag more genuine pages (up to twice as many) and lowers its AUC on AIForge-Doc.
Keeping renders that fail the OCR check inflates every score on \oursbench but also costs transfer to AIForge-Doc, so we keep the check: the outside set, not our own, tests what the data teaches.

\section{Conclusion}
\label{sec:conclusion}

\ours measures document tampering regime with twins: forgeries that differ from a real page only by the edit, built from frozen plans so that the generator and the attack scope can be changed one at a time, with a training set built the same way.
On \ours, zero-shot vision detectors are close to chance at the page level, the one strong MLLM raises many false alarms, and a vision map can find the edited field while its page score cannot say whether there is one; the two model families fail on opposite attacks.
Training on \ours closes much of this gap: a compact detector outperforms every zero-shot model, and a fine-tuned open MLLM localizes better than the best zero-shot MLLM.
The twin design also shows where training stops, on spliced fields from a generator the detector has not seen, which is where we expect the next detectors to be tested.
On AIForge-Doc, built by others with generators it never saw, the trained detector matches the best zero-shot detector, while the fine-tuned MLLM's gains do not carry over.
At equal size, a detector trained on \ours transfers to AIForge-Doc while one trained on AIForge-Doc's training split is at chance on \oursbench, and switching off matched negatives or pairing makes the trained detector flag more genuine pages: the twins matter for training as well as for evaluation.

We will release \oursbench, \ourstrain, the frozen plans, the rendering and evaluation code and the trained models; limitations, licensing and societal impact are discussed in the supplementary material.

\section*{LLM Usage Statement}
We used Claude (Anthropic), through the Claude Code agent, in the following parts of this work.
\emph{Writing:} Polish text in every section, including structure, wording and condensing; the authors reviewed and edited all text.
\emph{Code and analysis:} debugging the data-construction, computing metrics from logged model outputs. Every reported number is produced by these scripts from model outputs, not written by the LLM.
LLMs are also part of the method: a vision-language model labels editable fields and an LLM writes and verifies the coupled-edit plans (\cref{sec:plans}), and Claude Opus~5, Claude Sonnet~5 and open MLLMs are evaluated as subjects (\cref{sec:protocol}).
The authors take full responsibility for the content of the paper.

\bibliographystyle{unsrtnat}
\bibliography{main,related}

@String(CVPR= {IEEE Conf. Comput. Vis. Pattern Recog.})

@String(ICCV= {Int. Conf. Comput. Vis.})

@String(AAAI = {AAAI})

@String(CVPR  = {CVPR})

@String(ICCV  = {ICCV})

@inproceedings{qu2023doctamper,
  title={Towards robust tampered text detection in document image: New dataset and new solution},
  author={Qu, Chenfan and Liu, Chongyu and Liu, Yuliang and Chen, Xinhong and Peng, Dezhi and Guo, Fengjun and Jin, Lianwen},
  booktitle={2023 IEEE/CVF Conference on Computer Vision and Pattern Recognition (CVPR)},
  pages={5937--5946},
  year={2023},
  organization={IEEE}
}

@article{yu2025fsts,
  title={Toward Real-world Text Image Forgery Localization: Structured and Interpretable Data Synthesis},
  author={Yu, Zeqin and Xie, Haotao and Zhang, Jian and Ni, Jiangqun and Su, Wenkang and Huang, Jiwu},
  journal={Advances in Neural Information Processing Systems},
  volume={38},
  year={2026}
}

@article{tdoc2026,
  title={Leveraging Contrastive Learning for a Similarity-Guided Tampered Document Data Generation Pipeline},
  author={Dhouib, Mohamed and Buscaldi, Davide and Vanier, Sonia and Shabou, Aymen},
  journal={arXiv preprint arXiv:2602.17322},
  year={2026}
}

@inproceedings{qu2025daf,
  title={Revisiting tampered scene text detection in the era of generative AI},
  author={Qu, Chenfan and Zhong, Yiwu and Guo, Fengjun and Jin, Lianwen},
  booktitle={Proceedings of the AAAI Conference on Artificial Intelligence},
  volume={39},
  number={1},
  pages={694--702},
  year={2025}
}

@inproceedings{wong2025adcdnet,
  title={Adcd-net: Robust document image forgery localization via adaptive dct feature and hierarchical content disentanglement},
  author={Wong, Kahim and Zhou, Jicheng and Wu, Haiwei and Si, Yain-Whar and Zhou, Jiantao},
  booktitle={2025 IEEE/CVF International Conference on Computer Vision (ICCV)},
  pages={19280--19289},
  year={2025},
  organization={IEEE}
}

@article{wu2026aiforgedoc,
  title={AIForge-Doc: A Benchmark for Detecting AI-Forged Tampering in Financial and Form Documents},
  author={Wu, Jiaqi and Zhou, Yuchen and Xu, Muduo and Liang, Zisheng and Ren, Simiao and Xue, Jiayu and Yang, Meige and Chen, Siying and Huan, Jingheng},
  journal={arXiv preprint arXiv:2602.20569},
  year={2026}
}

@article{wu2026forgerjudge,
  title={When the Forger Is the Judge: GPT-Image-2 Cannot Recognize Its Own Faked Documents},
  author={Wu, Jiaqi and Zhou, Yuchen and Ng, Dennis Tsang and Shen, Xingyu and Zewde, Kidus and Raj, Ankit and Duong, Tommy and Ren, Simiao},
  journal={arXiv preprint arXiv:2604.25213},
  year={2026}
}

@article{zhao2026docforge,
  title={DOCFORGE-BENCH: A Comprehensive 0-shot Benchmark for Document Forgery Detection and Analysis},
  author={Zhao, Zengqi and Xia, Weidi and Wei, En and Zhang, Yan and Mo, Jane and Zhang, Tiannan and Dai, Yuanqin and Chen, Zexi and Tao, Yiran and Ren, Simiao},
  journal={arXiv preprint arXiv:2603.01433},
  year={2026}
}

@article{liang2025mllmdoc,
  title={Can Multi-modal (reasoning) LLMs detect document manipulation?},
  author={Liang, Zisheng and Zewde, Kidus and Singh, Rudra Pratap and Patil, Disha and Chen, Zexi and Xue, Jiayu and Yao, Yao and Chen, Yifei and Liu, Qinzhe and Ren, Simiao},
  journal={arXiv preprint arXiv:2508.11021},
  year={2025}
}

@inproceedings{textshield2026,
  title={Textshield-r1: Reinforced reasoning for tampered text detection},
  author={Qu, Chenfan and Zhong, Yiwu and Liu, Jian and Zhu, Xuekang and Yu, Bohan and Jin, Lianwen},
  booktitle={Proceedings of the AAAI Conference on Artificial Intelligence},
  volume={40},
  number={10},
  pages={8621--8629},
  year={2026}
}

@inproceedings{huang2025sida,
  title={Sida: Social media image deepfake detection, localization and explanation with large multimodal model},
  author={Huang, Zhenglin and Hu, Jinwei and Li, Xiangtai and He, Yiwei and Zhao, Xingyu and Peng, Bei and Wu, Baoyuan and Huang, Xiaowei and Cheng, Guangliang},
  booktitle={2025 IEEE/CVF Conference on Computer Vision and Pattern Recognition (CVPR)},
  pages={28831--28841},
  year={2025},
  organization={IEEE}
}

@inproceedings{xu2025fakeshield,
  title={Fakeshield: Explainable image forgery detection and localization via multi-modal large language models},
  author={Xu, Zhipei and Zhang, Xuanyu and Li, Runyi and Tang, Zecheng and Huang, Qing and Zhang, Jian},
  booktitle={International Conference on Learning Representations},
  volume={2025},
  pages={31186--31216},
  year={2025}
}

@article{shield2024,
  title={Shield: An evaluation benchmark for face spoofing and forgery detection with multimodal large language models},
  author={Shi, Yichen and Gao, Yuhao and Lai, Yingxin and Wang, Hongyang and Feng, Jun and He, Lei and Wan, Jun and Chen, Changsheng and Yu, Zitong and Cao, Xiaochun},
  journal={Visual Intelligence},
  volume={3},
  number={1},
  pages={9},
  year={2025},
  publisher={Springer}
}

@inproceedings{guillaro2023trufor,
  title={Trufor: Leveraging all-round clues for trustworthy image forgery detection and localization},
  author={Guillaro, Fabrizio and Cozzolino, Davide and Sud, Avneesh and Dufour, Nicholas and Verdoliva, Luisa},
  booktitle={2023 IEEE/CVF conference on computer vision and pattern recognition (CVPR)},
  pages={20606--20615},
  year={2023},
  organization={IEEE}
}

@inproceedings{ojha2023univfd,
  title={Towards universal fake image detectors that generalize across generative models},
  author={Ojha, Utkarsh and Li, Yuheng and Lee, Yong Jae},
  booktitle={2023 IEEE/CVF Conference on Computer Vision and Pattern Recognition (CVPR)},
  pages={24480--24489},
  year={2023},
  organization={IEEE}
}

@article{Tan2019EfficientNetRM,
  title={EfficientNet: Rethinking Model Scaling for Convolutional Neural Networks},
  author={Mingxing Tan and Quoc V. Le},
  journal={ArXiv},
  year={2019},
  volume={abs/1905.11946}
}

@misc{opus5,
  author       = {{Anthropic}},
  title        = {System Card: {Claude Opus 5}},
  year         = {2026},
  month        = jul,
  howpublished = {\url{https://www.anthropic.com/model-card}},
  note         = {Model: \texttt{claude-opus-5}. Accessed: 2026-11-16}
}

@misc{sonnet5,
  author       = {{Anthropic}},
  title        = {System Card: {Claude Sonnet 5}},
  year         = {2026},
  month        = jun,
  howpublished = {\url{https://www.anthropic.com/model-card}},
  note         = {Model: \texttt{claude-sonnet-5}. Accessed: 2026-11-16}
}

@article{bai2025qwen3vl,
  title={Qwen3-vl technical report},
  author={Bai, Shuai and Cai, Yuxuan and Chen, Ruizhe and Chen, Keqin and Chen, Xionghui and Cheng, Zesen and Deng, Lianghao and Ding, Wei and Gao, Chang and Ge, Chunjiang and others},
  journal={arXiv preprint arXiv:2511.21631},
  year={2025}
}

@article{bai2025qwen25vl,
  title={Qwen2.5-VL Technical Report},
  author={Shuai Bai and Ke-qin Chen and Xue-Jing Liu and Jia-Lin Wang and Wen-Bin Ge and Si-Bo Song and Kai Dang and Peng Wang and Shi-Jie Wang and Jun Tang and Hu-Men Zhong and Yuanzhi Zhu and Ming-Hsuan Yang and Zhao-Hai Li and Jian-Qiang Wan and Peng-Fei Wang and Wei Ding and Zheren Fu and Yiheng Xu and Jiabo Ye and Xi Zhang and Tian-Bao Xie and Zesen Cheng and Hang Zhang and Zhi-Bo Yang and Hai-Yang Xu and Jun-Yang Lin},
  journal={ArXiv},
  year={2025},
  volume={abs/2502.13923},
  url={https://api.semanticscholar.org/CorpusID:276449796}
}

@misc{flux2,
    author       = {{Black Forest Labs}},
    title        = {{FLUX.2: Frontier Visual Intelligence}},
    year         = {2025},
    howpublished = {\url{https://bfl.ai/blog/flux-2}},
}

@misc{flux-2-klein-2026,
    author       = {{Black Forest Labs}},
    title        = {{FLUX.2 [klein]: Towards Interactive Visual Intelligence}},
    year         = {2026},
    howpublished = {\url{https://bfl.ai/blog/flux2-klein-towards-interactive-visual-intelligence}},
}

@misc{bfl2026flux3,
  author       = {{Black Forest Labs}},
  title        = {{FLUX 3}},
  year         = {2026},
  month        = jul,
  howpublished = {\url{https://bfl.ai/blog}},
  note         = {Announced July 23, 2026. Model: FLUX 3 Image. Accessed: 2026-11-16}
}

@article{wu2025qwenimage,
  title={Qwen-image technical report},
  author={Wu, Chenfei and Li, Jiahao and Zhou, Jingren and Lin, Junyang and Gao, Kaiyuan and Yan, Kun and Yin, Sheng-ming and Bai, Shuai and Xu, Xiao and Chen, Yilei and others},
  journal={arXiv preprint arXiv:2508.02324},
  year={2025}
}

@inproceedings{park2019cord,
  title={Cord: a consolidated receipt dataset for post-ocr parsing},
  author={Park, Seunghyun and Shin, Seung and Lee, Bado and Lee, Junyeop and Surh, Jaeheung and Seo, Minjoon and Lee, Hwalsuk},
  booktitle={Workshop on document intelligence at NeurIPS},
  volume={2019},
  number={1},
  pages={5},
  year={2019}
}

@inproceedings{huang2019sroie,
  title={Icdar2019 competition on scanned receipt ocr and information extraction},
  author={Huang, Zheng and Chen, Kai and He, Jianhua and Bai, Xiang and Karatzas, Dimosthenis and Lu, Shijian and Jawahar, CV},
  booktitle={2019 International Conference on Document Analysis and Recognition (ICDAR)},
  pages={1516--1520},
  year={2019},
  organization={IEEE}
}

@article{sun2021wildreceipt,
  title={Spatial dual-modality graph reasoning for key information extraction},
  author={Sun, Hongbin and Kuang, Zhanghui and Yue, Xiaoyu and Lin, Chenhao and Zhang, Wayne},
  journal={arXiv preprint arXiv:2103.14470},
  year={2021}
}

@inproceedings{simsa2023docile,
  title={Docile benchmark for document information localization and extraction},
  author={{\v{S}}imsa, {\v{S}}t{\v{e}}p{\'a}n and {\v{S}}ulc, Milan and U{\v{r}}i{\v{c}}{\'a}{\v{r}}, Michal and Patel, Yash and Hamdi, Ahmed and Koci{\'a}n, Mat{\v{e}}j and Skalick{\`y}, Maty{\'a}{\v{s}} and Matas, Ji{\v{r}}{\'\i} and Doucet, Antoine and Coustaty, Micka{\"e}l and others},
  booktitle={International Conference on Document Analysis and Recognition},
  pages={147--166},
  year={2023},
  organization={Springer}
}

@inproceedings{xu2022xfund,
  title={XFUND: A benchmark dataset for multilingual visually rich form understanding},
  author={Xu, Yiheng and Lv, Tengchao and Cui, Lei and Wang, Guoxin and Lu, Yijuan and Florencio, Dinei and Zhang, Cha and Wei, Furu},
  booktitle={Findings of the association for computational linguistics: ACL 2022},
  pages={3214--3224},
  year={2022}
}

@article{medvet2011ghega,
  title={A probabilistic approach to printed document understanding},
  author={Medvet, Eric and Bartoli, Alberto and Davanzo, Giorgio},
  journal={International Journal on Document Analysis and Recognition (IJDAR)},
  volume={14},
  number={4},
  pages={335--347},
  year={2011},
  publisher={Springer}
}

@techreport{entrust2024fraud,
  author      = {{Entrust Cybersecurity Institute}},
  title       = {2025 Identity Fraud Report: Deepfake Attacks Strike Every Five Minutes amid 244\% Surge in Digital Document Forgeries},
  institution = {Entrust},
  year        = {2024},
  note        = {Released November 2024; data window September 2023 -- August 2024. \url{https://www.entrust.com/sites/default/files/documentation/reports/2025-identity-fraud-report.pdf}},
}

@misc{gaetano2026receipts,
  author       = {Chris Gaetano},
  title        = {Use of {AI} receipts in expense fraud soars},
  howpublished = {Accounting Today, \url{https://www.accountingtoday.com/news/use-of-ai-receipts-in-expense-fraud-soars}},
  year         = {2026},
  note         = {June 23, 2026; AppZen platform data},
}

@inproceedings{brooks2023instructpix2pix,
  title={Instructpix2pix: Learning to follow image editing instructions},
  author={Brooks, Tim and Holynski, Aleksander and Efros, Alexei A},
  booktitle={2023 IEEE/CVF Conference on Computer Vision and Pattern Recognition (CVPR)},
  pages={18392--18402},
  year={2023},
  organization={IEEE}
}

@article{zhang2023magicbrush,
  title={Magicbrush: A manually annotated dataset for instruction-guided image editing},
  author={Zhang, Kai and Mo, Lingbo and Chen, Wenhu and Sun, Huan and Su, Yu},
  journal={Advances in neural information processing systems},
  volume={36},
  pages={31428--31449},
  year={2023}
}

@inproceedings{sheynin2024emu,
  title={Emu edit: Precise image editing via recognition and generation tasks},
  author={Sheynin, Shelly and Polyak, Adam and Singer, Uriel and Kirstain, Yuval and Zohar, Amit and Ashual, Oron and Parikh, Devi and Taigman, Yaniv},
  booktitle={2024 ieee/cvf conference on computer vision and pattern recognition (cvpr)},
  pages={8871--8879},
  year={2024},
  organization={IEEE}
}

@inproceedings{tuo2024anytext,
  title={Anytext: Multilingual visual text generation and editing},
  author={Tuo, Yuxiang and Xiang, Wangmeng and He, Jun-Yan and Geng, Yifeng and Xie, Xuansong},
  booktitle={International Conference on Learning Representations},
  volume={2024},
  pages={56783--56799},
  year={2024}
}

@article{labs2025kontext,
  title={Flux. 1 kontext: Flow matching for in-context image generation and editing in latent space},
  author={Labs, Black Forest and Batifol, Stephen and Blattmann, Andreas and Boesel, Frederic and Consul, Saksham and Diagne, Cyril and Dockhorn, Tim and English, Jack and English, Zion and Esser, Patrick and others},
  journal={arXiv preprint arXiv:2506.15742},
  year={2025}
}

@article{seedream2025,
  title={Seedream 4.0: Toward next-generation multimodal image generation},
  author={Seedream, Team and Chen, Yunpeng and Gao, Yu and Gong, Lixue and Guo, Meng and Guo, Qiushan and Guo, Zhiyao and Hou, Xiaoxia and Huang, Weilin and Huang, Yixuan and others},
  journal={arXiv preprint arXiv:2509.20427},
  year={2025}
}

@misc{google2025geminiimage,
  author       = {{Google}},
  title        = {Introducing {Gemini 2.5 Flash Image}, our state-of-the-art image model},
  year         = {2025},
  month        = aug,
  howpublished = {\url{https://developers.googleblog.com/en/introducing-gemini-2-5-flash-image/}},
  note         = {Google Developers Blog, August 26, 2025. Accessed: 2026-11-16}
}

@misc{openai2026gptimage2,
  author       = {{OpenAI}},
  title        = {Introducing {ChatGPT Images 2.0}},
  year         = {2026},
  month        = apr,
  howpublished = {\url{https://openai.com/index/introducing-chatgpt-images-2-0/}},
  note         = {Model: \texttt{gpt-image-2}. Accessed: 2026-11-16}
}

@article{okamoto2023fdvied,
  title={Image generation and learning strategy for deep document forgery detection},
  author={Okamoto, Yamato and Genki, Osada and Yahiro, Iu and Hasegawa, Rintaro and Zhu, Peifei and Kataoka, Hirokatsu},
  journal={arXiv preprint arXiv:2311.03650},
  year={2023}
}

@article{wang2023dire,
  title={DIRE for Diffusion-Generated Image Detection},
  author={Zhen-Dong Wang and Jian-Min Bao and Wen-Gang Zhou and Wei-Lun Wang and He-Zhen Hu and Hong Chen and Hou-Qiang Li},
  journal={2023 IEEE/CVF International Conference on Computer Vision (ICCV)},
  year={2023},
  pages={22388-22398},
  url={https://api.semanticscholar.org/CorpusID:257557819}
}

@inproceedings{qu2024textsleuth,
  title={TextSleuth: Towards Explainable Tampered Text Detection},
  author={Chen-Fan Qu and Jian Liu and Hao-Xin Chen and Baihan Yu and Jing-Jing Liu and Wei-Qiang Wang and Lian-Wen Jin},
  year={2024},
  url={https://api.semanticscholar.org/CorpusID:274859658}
}

@article{zhao2021docattack,
  title={Deep learning-based forgery attack on document images},
  author={Zhao, Lin and Chen, Changsheng and Huang, Jiwu},
  journal={IEEE Transactions on Image Processing},
  volume={30},
  pages={7964--7979},
  year={2021},
  publisher={IEEE}
}

@article{zhang2024forgerygpt,
  title={ForgeryGPT: A Multimodal LLM for Interpretable Image Forgery Detection and Localization},
  author={Fan-Rui Zhang and Jia-Wei Liu and Jia-Ying Zhu and Esther Sun and Dong Li and Qiang Zhang and Zheng-Jun Zha},
  journal={IEEE Transactions on Image Processing},
  year={2024},
  volume={35},
  pages={10241-10256},
  url={https://api.semanticscholar.org/CorpusID:287121936}
}

@article{kang2025legion,
  title={LEGION: Learning to Ground and Explain for Synthetic Image Detection},
  author={Heng-Rui Kang and Siwei Wen and Zichen Wen and Jun-Yan Ye and Wei-Jia Li and Pei-Lin Feng and Baichuan Zhou and Bin Wang and Da-Hua Lin and Lin-Feng Zhang and Cong-Hui He},
  journal={2025 IEEE/CVF International Conference on Computer Vision (ICCV)},
  year={2025},
  pages={18937-18947},
  url={https://api.semanticscholar.org/CorpusID:277113477}
}

@inproceedings{zhang2026aegis,
  title={AEGIS: A Holistic Benchmark for Evaluating Forensic Analysis of AI-Generated Academic Images},
  author={Bo Zhang and Tzu-Yen Ma and Zichen Tang and Junpeng Ding and Zi-Rui Wang and Yizhuo Zhao and Pei Gao and Zijie Xi and Zi-Xin Ding and Haiyang Sun and Haocheng Gao and Yuan Liu and Liangjia Wang and Yiling Huang and Yu-Jie Wang and Yuyue Zhang and Ronghui Xi and Yuan-Ze Li and Jiachen Liu and Zhongjun Yang and E. Haihong},
  booktitle={Annual Meeting of the Association for Computational Linguistics},
  year={2026},
  url={https://api.semanticscholar.org/CorpusID:287915931}
}

\clearpage
\appendix
\section*{Supplementary Material}
\section{Limitations}
\label{sup:limits}
Masks are line rectangles, not pixel-tight outlines.
There is no control in which a field is regenerated with its \emph{original} value, so a detection means ``tampered or synthetic pixels'', not tampering alone.
Two generators are rendered; the training set uses one, and both trained models are one architecture each (the MLLM is a single run).
The ablations are single runs, and the dataset comparison is limited to 1,864 training forgeries, all that AIForge-Doc's training split keeps after pairing and removing pages near either test set.
The training corpora overlap the test corpora (different pages of the same sources), except SROIE and Ghega.
Regeneration (\Fone) excludes small pages, so it contains few receipts.
The clean AIForge-Doc subset is small (309 forgeries) and mostly SROIE receipts edited by one of its two generators.
TruFor and ADCD-Net ran out of memory on 5\% and 4\% of the largest images, which are excluded and counted.
For invoices, forms and technical pages, document type and corpus are the same variable; only receipts come from several corpora.

\section{Release, licenses and societal impact}
\label{sup:ethics}
\paragraph{Release.} We will release \oursbench, \ourstrain, the frozen plans, the rendering and evaluation code and the trained models. Source pages remain under the licenses of their corpora; where a corpus's terms do not permit redistributing derived images, we release the plans and the scripts that regenerate the forgeries from the original download.
\paragraph{Personal data.} All pages come from public research corpora released by their authors for document understanding; we add no new pages. Replacement values are drawn from other documents of the same corpus split, so the forgeries introduce no personal information beyond what the corpora already contain. No human subjects were involved.
\paragraph{Societal impact.} The pipeline produces convincing document forgeries and is therefore dual-use. It relies only on openly available image editors and adds no editing capability beyond them, and our results show that current detectors miss such edits; we release the data to measure and train detectors, not to improve forgery.

\section{Data construction details}
\label{sup:data}

\paragraph{Rendering.}
\Ftwo and \Fthree crop the target line tightly (minimum 64\,px, aspect ratio at most 7), upscale the crop, let the generator rewrite the value with a fixed prompt (4 steps, guidance 1.0 for FLUX.2-klein), and paste the crop back.
A wider crop lets the model copy the old value from its context: on a pilot of 120 pages the tight crop changed the value in 95.8\% of \Ftwo and 80.0\% of \Fthree renders, against 62.5\% and 31.7\% with a page window.
\Fone renders the whole page at 1024\,px and is restricted to pages at least 768\,px on the short side.
Qwen-Image-Edit (the 2511 release) runs with its upstream defaults (40 steps, true classifier-free guidance 4.0 with an empty negative prompt, guidance 1.0); neither generator is tuned by us, and both use the same plans, prompts and seeds. Qwen-Image-Edit snaps the crop to its own resolution buckets, so its output is resized back to the crop with Lanczos before pasting; the mismatch is logged per render.
In bf16 on 40\,GB GPUs, FLUX.2-klein renders a \Ftwo page in about 1.5\,s on one GPU; Qwen-Image-Edit, whose 20B-parameter transformer must be split across four GPUs, takes about 84\,s.

\paragraph{OCR check.}
Every render is read back by OCR (Tesseract) inside the edited region and kept only if it shows the planned value. Pass rates per corpus are in \cref{fig:data}; failures are final and reported.

\paragraph{Why \Fone needs its own negative.}
On the earlier full test table, a single image statistic (Laplacian variance) separated \Fone forgeries from untouched pages at AUC 0.836; decomposing the pipeline showed the whole effect comes from the resize round trip (the generator's VAE alone: 0.543). Applying the same resize to the genuine page removes it (\cref{fig:protocol}a).

\paragraph{Localization items.}
Distractors are ranked by format signature first (so a date written ``Nov'' is not set against dates written ``05/14/22''), then value type, position and glyph height. For 19\% of items the option text alone may give a hint (\texttt{text\_channel\_open}); accuracy on the remaining items is within 1.8 points of the headline for every model.

\section{Additional results}
\label{sup:results}

\begin{figure}[h]
  \centering
  \includegraphics[width=\linewidth]{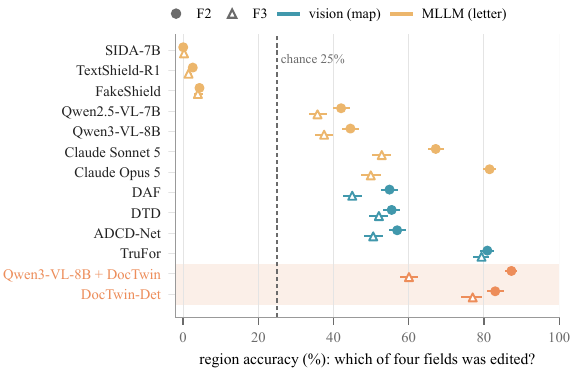}
  \caption{\textbf{Localization with 95\% intervals}, \Ftwo and \Fthree separately (the localization block of \cref{tab:main}). Vision models answer with their map, MLLMs with a letter; chance 25\%.}
  \label{fig:locate}
\end{figure}

\begin{figure}[h]
  \centering
  \includegraphics[width=\linewidth]{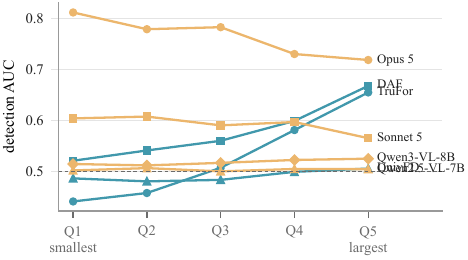}
  \caption{\textbf{Detection AUC by edit size} (quintiles of mask area, all cells pooled per stratum). Vision detectors improve as the edit grows (TruFor 0.44 $\rightarrow$ 0.66); Claude Opus~5 does the opposite (0.81 $\rightarrow$ 0.72). On the full test table the median edit covers 0.11\% of the page.}
  \label{fig:size}
\end{figure}

\begin{figure}[h]
  \centering
  \includegraphics[width=0.62\linewidth]{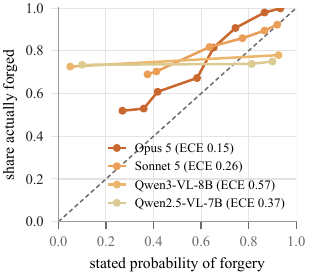}
  \caption{\textbf{Calibration of MLLM confidence}: stated probability of forgery against the share of images that are forged (bins with at least 30 images; 74\% of test images are forgeries). Expected calibration error in brackets. The open models' confidence carries almost no information: Qwen3-VL-8B states one of two levels (about 5\% or 93\%) and both bins are about three quarters forged.}
  \label{fig:calib}
\end{figure}

\begin{table}[h]
  \centering
  \footnotesize
  \setlength{\tabcolsep}{2.4pt}
  \begin{tabular}{@{}lcccccc@{}}
    \toprule
    Model & CORD & SROIE & WildR. & DocILE & XFUND & Ghega \\
    \midrule
    UnivFD & 0.505 & 0.499 & 0.517 & 0.487 & 0.479 & 0.471 \\
    TruFor & 0.443 & 0.583 & 0.729 & 0.462 & 0.544 & 0.440 \\
    DAF & 0.487 & 0.716 & 0.679 & 0.527 & 0.515 & 0.519 \\
    Qwen2.5-VL-7B & 0.494 & 0.499 & 0.507 & 0.508 & 0.510 & 0.501 \\
    Qwen3-VL-8B & 0.546 & 0.521 & 0.533 & 0.516 & 0.517 & 0.500 \\
    Claude Sonnet 5 & 0.699 & 0.581 & 0.592 & 0.613 & 0.548 & 0.610 \\
    Claude Opus 5 & 0.906 & 0.724 & 0.776 & 0.774 & 0.648 & 0.841 \\
    \midrule
    \oursdet$^\ast$ & 0.816 & 0.893 & 0.878 & 0.850 & 0.867 & 0.877 \\
    \oursvl & 0.789 & 0.696 & 0.775 & 0.683 & 0.579 & 0.571 \\
    \bottomrule
  \end{tabular}
  \caption{\textbf{Detection AUC by corpus}, all scopes and generators pooled within a corpus, each against its own matched negatives. Bottom: trained on \ourstrain, which has no SROIE or Ghega pages ($^\ast$mean of three seeds).}
  \label{tab:det_corpus}
\end{table}

\begin{table}[h]
  \centering
  \footnotesize
  \setlength{\tabcolsep}{3pt}
  \begin{tabular}{@{}lcccccc@{}}
    \toprule
     & \multicolumn{2}{c}{\Fone} & \multicolumn{2}{c}{\Ftwo} & \multicolumn{2}{c}{\Fthree} \\
    \cmidrule(lr){2-3}\cmidrule(lr){4-5}\cmidrule(l){6-7}
    Model & BA & FAR & BA & FAR & BA & FAR \\
    \midrule
    UnivFD & 0.50 & 0.01 & 0.50 & 0.01 & 0.50 & 0.01 \\
    TruFor & 0.43 & 0.23 & 0.56 & 0.25 & 0.58 & 0.26 \\
    DAF & 0.53 & 0.88 & 0.53 & 0.85 & 0.53 & 0.86 \\
    \bottomrule
  \end{tabular}
  \caption{\textbf{Vision detectors at their default threshold (0.5)}, mean of the two generators. BA: balanced accuracy; FAR: false-alarm rate on genuine pages. Reported for completeness only: the threshold is not chosen for this data.}
  \label{tab:default_thr}
\end{table}

\paragraph{Failed inferences.}
Excluded and counted, never scored: TruFor 387 error records (out of memory on the largest pages, 5.1\% of rows), ADCD-Net 323 (4.2\%), Claude Opus~5 187 in detection and 245 in localization (mostly empty replies), Claude Sonnet~5 3 and 61; every other model at most 1.

\paragraph{Pixel-level localization.}
Best pixel F1 over thresholds (Oracle-F1) on \Ftwo and \Fthree forgeries: TruFor 0.398, ADCD-Net 0.331, DTD 0.281, DAF 0.171. At those thresholds the zero-shot maps fire on 82--99\% of genuine pages. \oursdet reaches 0.574 (seeds 0.593, 0.564, 0.566).

\section{Training details}
\label{sup:train}
\paragraph{\oursdet.} EfficientNet-B0 with a joint detection and segmentation head (segmentation loss weight 2), trained on \ourstrain, 19,436 forgeries and their 12,579 genuine twins (FLUX.2-klein, \Fone + \Ftwo + \Fthree, OCR check passed; \Fone paired with its resized twin). Images are resized to 512\,px; bf16; up to 40 epochs with early stopping (patience 10) on the validation split; seeds 0, 1, 2. Calibration error is 0.23--0.25 across seeds.
\paragraph{\oursvl.} Qwen3-VL-8B with LoRA rank 32, $\alpha$ 64, on all linear layers including the vision tower, one epoch (2,493 steps on 4 GPUs) over 12,579 ``no'', 12,579 ``yes'' and 14,736 localization examples built from the same pages with the evaluation's own prompts; served with vLLM, images at most 1568\,px on the long side. Single run. The training answers carried a fixed confidence (90), so the fine-tuned model states one confidence level and its detection AUC reduces to its yes/no accuracy.

\paragraph{Ablation runs.} Every ablation copies \oursdet's training settings and changes only the training data; one seed each, checkpoint chosen on the same validation split (minus any held-out corpus).
\emph{Dataset vs.\ dataset} (\cref{tab:recipe}, top): AIForge-Doc's training split has 3,249 forgeries and ships no pairing; we pair 3,235 of them with their exact original (1,135 from its genuine pages, 2,100 recovered from the raw corpora, pixel-identical outside the mask) and drop 14 without one, which makes it a stronger training set than as released. We then drop every pair near a page of our test set by perceptual hash (813, since AIForge-Doc draws on all of CORD, including its test split) or near an AIForge-Doc test page (352: AIForge-Doc's own training and test splits share source pages). The 2,070 pairs left give 1,864 training forgeries and 206 for validation; the \ours run samples 1,864 forgeries (416 \Fone, 766 \Ftwo, 682 \Fthree) from \ourstrain, with fewer genuine pages (1,193 against 1,836), since \Ftwo and \Fthree of a page share one original.
\emph{Recipe switches} (\cref{tab:recipe}, middle and bottom): the OCR-check run adds renders that failed the check to the candidate pool and subsamples it to the full recipe's number of training entries; the pairing runs split the training pages in half (seed 0), and the other-page run trains on the forgeries of one half with negatives of the same kind (source page, or resized page for \Fone) from the other half.
\emph{Leave one corpus out}: every run trains on the same number of pages, the size of the smallest leave-one-out pool, drawn from the remaining corpora; the control draws the same number from all four.

\section{The AIForge-Doc outside test}
\label{sup:aiforge}
We use the test split of AIForge-Doc v1: 812 forgeries, each with one numeric field inpainted by Gemini~2.5 Flash Image (727) or Ideogram~v2 (85), from CORD, SROIE, WildReceipt and XFUND, and 812 genuine pages.
\paragraph{Why a clean subset.} Only 90 forgeries find their own original among the genuine pages, and within a corpus the genuine pages differ in size from the forgeries (WildReceipt median $435\times479$ against $450\times550$), so scoring forgeries against them is unpaired and open to a size shortcut. Where the original is found, the forgery is identical to it outside the mask: AIForge-Doc forgeries are splices, built like our \Ftwo. By perceptual hash, 455 of the 812 forgeries are near a page of the public training splits that \ourstrain also uses (CORD 161, WildReceipt 229, XFUND 65); any model trained on those splits has seen them.
\paragraph{Clean pairs.} We keep 309 forgeries that are paired with their own original and are not near any \ourstrain page: 25 originals come from AIForge-Doc's genuine pages and 284 are recovered from the raw corpora, accepted only if they have the same size and are pixel-identical outside the mask. SROIE, which has no pages in \ourstrain, gives 189 of them. Scoring follows \cref{sec:protocol}: each forgery against its own original, one cell per generator. There are no localization items, since AIForge-Doc has no OCR of the other fields.
\paragraph{Per corpus.} \oursdet reaches 0.86 AUC on SROIE (186 forgeries), 0.63 on WildReceipt (105) and 0.57 on XFUND (18, too few to read); TruFor reaches 0.77 and 0.87 on SROIE and WildReceipt.

\end{document}